\documentclass{article}

\usepackage[main, final]{neurips_2026}

\usepackage[utf8]{inputenc} 
\usepackage[T1]{fontenc}    
\usepackage{hyperref}       
\usepackage{url}            
\usepackage{booktabs}       
\usepackage{amsfonts}       
\usepackage{nicefrac}       
\usepackage{microtype}      
\usepackage{xcolor}         
\usepackage{amsmath}   
\usepackage{amssymb}   
\usepackage{amsfonts}  
\usepackage{amsmath}
\usepackage{amssymb}
\usepackage{mathtools}
\usepackage{amsthm}
\usepackage{etoolbox} 
\usepackage{booktabs}       
\usepackage{amsfonts}       
\usepackage{nicefrac}       
\usepackage{microtype}      
\usepackage{xcolor}         
\usepackage{multirow}
\usepackage{amsmath}
\usepackage{algorithm}
\usepackage{algorithmic}
\usepackage{amssymb}  
\usepackage{amsfonts}
\usepackage{dsfont}
\usepackage{wrapfig}
\usepackage{adjustbox}
\usepackage{caption}
\usepackage{tcolorbox}
\tcbuselibrary{listings, breakable, skins}
\usepackage{subcaption}
\usepackage{graphicx}
\usepackage{booktabs}
\usepackage{threeparttable}
\usepackage{caption}
\usepackage{makecell}
\usepackage{algorithm}
\title{Unsupervised Unlearnable Segmentation via Semantic Structure Disruption}

\author{Jiale Cai$^{1}$ \quad Zhihao Li$^{1}$ \quad  Gezheng Xu$^{1,}$\thanks{Corresponding authors} \quad Ruiyi Fang$^{1}$ \quad Hao Zheng$^{2}$  \\ \textbf{Zhimin Mei}$^{1}$ \quad \textbf{Song Tang}$^{3}$ \quad \textbf{Charles Ling}$^{1}$ \quad \textbf{Boyu Wang}$^{1,4}$ \vspace{0.3em}\\
$^{1}$ Western University \quad 
$^{2}$ Shenzhen Campus of Sun Yat-sen University \quad \\
$^{3}$ University of Shanghai for Science and Technology \quad
$^{4}$ Vector Institute\\
\texttt{\{zli3446,jcai336,gxu86,charles.ling\}@uwo.ca} \quad \texttt{zhengh239@mail.sysu.edu.cn} \\
\texttt{tangs@usst.edu.cn}\quad \texttt{ bwang@csd.uwo.ca}\\
}

\begin{document}

\maketitle

\begin{abstract}
Unlearnable examples (UEs) aim to prevent machine learning models from extracting useful information in protected training data. Extending UEs to segmentation is practically important but challenging, because pixel-level annotations are expensive to obtain and therefore cannot be assumed available when generating protective perturbations. This motivates us to study unsupervised unlearnable segmentation, where UE perturbations must be generated without segmentation annotations. Since dense prediction fundamentally relies on region-level affinity and cross-layer feature correspondence, effective segmentation data protection faces a twofold design challenge: perturbations should induce misleading alternatives to these structural priors, while the induced structure must remain easy to fit so that downstream segmentation models can adopt it during training. To address these challenges, we propose \textbf{DRIFT} (\textbf{D}isrupting \textbf{R}egion-level and \textbf{I}nterlayer \textbf{F}eature s\textbf{T}ructure), an unsupervised method that generates unlearnable examples for segmentation. Specifically, DRIFT constructs pseudo region-level affinity and pseudo cross-layer correspondence from clean-image features. It then optimizes perturbations to steer the extracted features of protected images toward the misleading pseudo-structure rather than the clean one, while an auxiliary structure learner, trained to predict pseudo-region assignments, explicitly encourages the induced structure to remain easy to fit. Extensive experiments across four segmentation datasets and multiple architectures demonstrate that DRIFT provides strong protection, consistently degrading the generalization performance of models trained on protected data and remaining competitive with the supervised UE baseline.

\end{abstract}

\section{Introduction}
As machine learning models become increasingly pervasive, preventing unauthorized use of data for model training has emerged as an important problem in trustworthy artificial intelligence. The abundance of publicly accessible online data has greatly fueled the success of modern learning systems~\citep{deng2009imagenet, brown2020language, liu2023contrastive}, but it has also raised growing concerns that personal, proprietary, or otherwise sensitive data may be collected and used to train models without the data owners' consent. Unlearnable examples (UEs) have recently been proposed as a data protection mechanism against such unauthorized learning~\citep{EMN,REM,TUE,li2025coin,wang2026dune,wang2024unlearnable,li2026when}. The key idea is to add imperceptible perturbations to training samples before release, such that models trained on the protected data fail to extract useful and generalizable knowledge, while the data remain visually unchanged to human observers.

While existing UE methods primarily target classification~\citep{GUE,14A,vtg,pue}, extending data protection to segmentation is equally important yet faces distinctive practical and technical challenges. On the practical side, pixel-level segmentation annotations are costly to obtain, and data owners rarely annotate dense labels solely for protection, making realistic protection scenarios largely annotation-free. On the technical side, segmentation relies on fine-grained spatial and structural understanding~\citep{fcn,unet,deeplabv2,mask2former}, whereas classification-oriented UE methods are not designed to explicitly disrupt such dense structural dependencies. Consequently, UE research specifically targeting segmentation remains limited. Among existing efforts, UnSeg~\citep{sun2024unseg} is a recent notable attempt, but it relies on pixel-level supervision and does not explicitly formulate protection as structural disruption. In practice, publicly released images, such as street-view, remote-sensing, and industrial inspection imagery, often lack segmentation annotations but may later be scraped, automatically annotated, or incorporated into dense-prediction training pipelines. This motivates annotation-free protection that does not require data owners to obtain costly pixel-level labels solely for perturbation generation. This leaves annotation-free segmentation protection underexplored.

\begin{wrapfigure}{r}{0.56\textwidth}
\vspace{-8pt}
\centering
\includegraphics[width=0.56\textwidth]{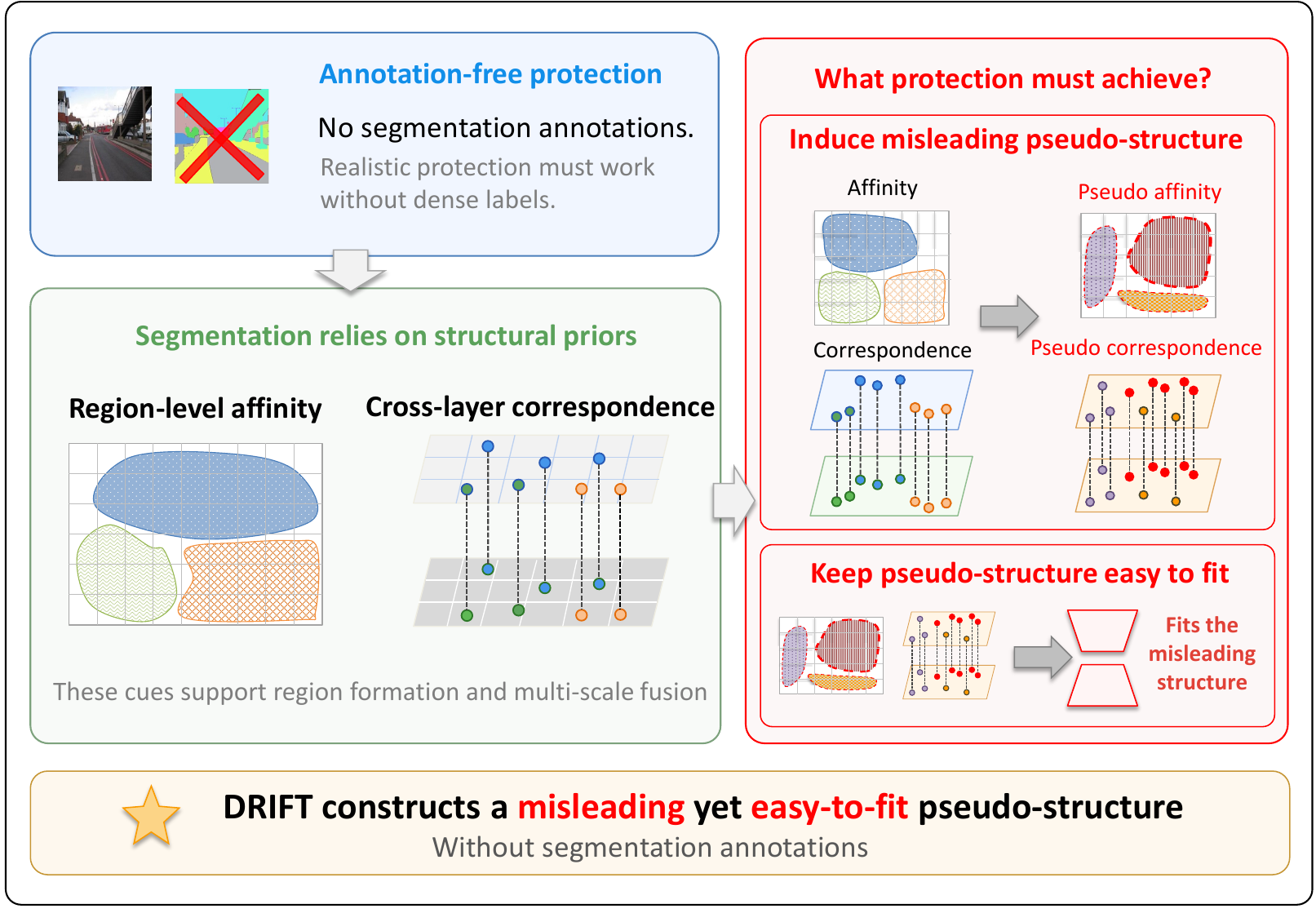}
\caption{DRIFT protects segmentation data by replacing clean segmentation structure with misleading yet easy-to-fit pseudo-structure in an unsupervised manner.}
\label{fig:teaser}
\vspace{-10pt}
\end{wrapfigure}
These practical and technical considerations suggest that achieving segmentation data protection should not merely transplant classification-oriented objectives, nor depend entirely on segmentation supervision. Instead, without access to segmentation annotations, it must address two key requirements: (i) perturbations must induce misleading alternatives to the structural priors that segmentation models rely on; and (ii) the induced misleading structure must remain easy for downstream segmentation models to fit during training.
Motivated by this perspective, we propose \textbf{DRIFT} (\textbf{D}isrupting \textbf{R}egion-level and \textbf{I}nterlayer \textbf{F}eature s\textbf{T}ructure), an unsupervised method to generate unlearnable examples for segmentation. As shown in Figure~\ref{fig:teaser}, the core insight of DRIFT is that segmentation data can be made unlearnable by replacing the structural priors it relies on with an easy-to-fit yet misleading pseudo-structure, without requiring any pixel-wise supervision. Specifically, DRIFT targets two such priors: region-level affinity among neighboring tokens and cross-layer correspondence for multi-scale fusion. It constructs pseudo-structures from clean-image features and trains a perturbation generator to steer the features of protected images toward these misleading ones. To ensure that the pseudo-structure is not only imposed as an external target but also learnable from the protected images, DRIFT introduces an auxiliary structure learner that fits the induced pseudo-region assignments and provides a binding objective for optimizing the perturbation generator.
Together, DRIFT protects segmentation data without using segmentation annotations, while directly targeting region-level affinity and cross-layer correspondence that segmentation models fundamentally rely on.

Our main contributions are summarized as follows:

\begin{itemize}
    \item We study \emph{unsupervised unlearnable segmentation}, motivated by the observation that pixel-level annotations are costly to obtain in realistic protection scenarios. Unlike classification, protecting dense prediction should directly target segmentation-specific structural cues rather than image-level category evidence or segmentation supervision.

    \item We propose \textbf{DRIFT}, the first unsupervised UE method designed around segmentation-specific structural priors. DRIFT derives pseudo structural targets directly from clean-image features at two complementary levels, region-level affinity and cross-layer correspondence, requiring no segmentation annotations or task-specific supervisory signals during perturbation generation.

    \item Through extensive experiments, we show that DRIFT consistently degrades downstream segmentation performance without using segmentation annotations, while achieving performance \textbf{competitive with the supervised segmentation UE method} in many settings. These results demonstrate the effectiveness of unsupervised structural protection for segmentation.
\end{itemize}

\section{Related Work}
Unlearnable examples (UEs) aim to protect training data by adding imperceptible perturbations that prevent unauthorized models from learning useful representations. The general principle is to make protected samples easy to fit during training but harmful for generalization, so that models trained on them perform poorly on clean test data. Existing UE methods have been primarily developed for classification, where perturbations are designed to induce spurious or misleading training signals rather than true semantic learning~\citep{EMN,GUE,TUE,vtg,14A,UC,liu2024multimodal,fuse}. These methods range from model-dependent approaches that rely on surrogate models or training-time optimization, to model-independent strategies leveraging random convolutions or class-wise linear separability~\citep{LSP,CUDA,AR}.

Although effective in classification, these methods are mostly designed around image-level supervision and classification-oriented learning dynamics, making them less tailored to segmentation, where structural cues play a central role beyond category evidence. UnSeg~\citep{sun2024unseg} formulates segmentation UE over instance masks, but it does not explicitly target the structural dependencies that segmentation models rely on, and its perturbation generation depends on supervision. In practice, segmentation annotations are costly to obtain, and realistic data protection scenarios are often annotation-free. Therefore, unsupervised UE for segmentation, where perturbations are crafted without segmentation annotations, remains underexplored. Our work differs from these two lines along distinct axes: unlike classification-oriented UE methods, we target segmentation-specific structural dependencies, including region-level affinity and cross-layer correspondence; unlike annotation-dependent segmentation UE methods such as UnSeg, we generate perturbations without segmentation annotations.

\section{Proposed Method}

We propose DRIFT (Disrupting Region-level and Interlayer Feature sTructure), an unsupervised method for generating unlearnable examples for the segmentation task.
DRIFT uses a frozen feature space to derive clean segmentation-related structural proxies, and then constructs an easy-to-fit, yet structurally misleading pseudo-structure.
It optimizes the perturbation generator to induce protected images to exhibit the pseudo-structure, rather than the clean structural proxies, through pseudo-region-level affinity and pseudo-cross-layer correspondence.

\subsection{Problem Setup}

Let $\mathcal{D}=\{\boldsymbol{x}_i\}_{i=1}^{N}$ denote the clean training images.
We assume that segmentation annotations are unavailable during perturbation generation.
Our goal is to learn a perturbation generator $\mathcal{G}_{\phi}$ that produces a bounded perturbation $ \boldsymbol{\delta}_i=\mathcal{G}_{\phi}(\boldsymbol{x}_i)$ for each image, with $\| \boldsymbol{\delta}_i\|_{\infty}\le\epsilon$, and yields the protected sample $\boldsymbol{x}_i^{u}=\boldsymbol{x}_i+ \boldsymbol{\delta}_i.$

The perturbation generator is trained without using segmentation annotations.
Instead, we use a frozen ViT-style encoder $F$ to extract token features from the clean and perturbed images.
For the input image $\boldsymbol{x}_i$, let
\begin{equation}
T_i^{(\ell)} = F^{(\ell)}(\boldsymbol{x}_i) \in \mathbb{R}^{N_t \times d},
\qquad
T_i^{u,(\ell)} = F^{(\ell)}(\boldsymbol{x}_i^{u}) \in \mathbb{R}^{N_t \times d},
\end{equation}
denote the features at layer $\ell$, where $N_t$ is the number of spatial tokens and $d$ is the feature dimension.

We use $T_i=T_i^{(L)}$ and $T_i^u=T_i^{u,(L)}$ to denote the last-layer clean and perturbed token features, respectively.
DRIFT uses the frozen clean features to construct a misleading pseudo-structure, and optimizes $\mathcal{G}_{\phi}$ such that the features of perturbed images become more compatible with this pseudo-structure than with the original clean structure.

\subsection{Label-Free Pseudo-Structure Construction}
\label{sec:pseudo_structure}

Preserving meaningful relationships among local representations has been explored in structure-aware representation learning~\cite{fang2022structure,fang2025homophily,fang2026graph}. Motivated by the importance of structural relationships, we construct misleading region-level affinities and cross-layer correspondences to disrupt segmentation learning.
We construct a pseudo-structure directly from clean-image features, without using segmentation annotations.
The goal is to derive a structurally misleading prior that can compete with the original segmentation-related structure while remaining easy to fit under small perturbation budgets.
We use $n,q,r$ to denote token indices and $\mathbf p_n\in\mathbb Z^2$ to denote the 2D token-grid coordinate of token $n$.

\paragraph{Clean structural primitives.}
Using the clean last-layer token features extracted by the frozen encoder, we first partition each image $\boldsymbol{x}_i$ into nonoverlapping $M$ proto-regions,
\begin{equation}
\mathcal{U}_i = \{U_i^{1}, \dots, U_i^{M}\},
\end{equation}
where each $U_i^{a}$ is a set of spatial tokens that are coherent in the frozen feature space.
These proto-regions serve as label-free proxies for segmentation-related regions.

For each token position $n$, let $u_i(n)\in\{1,\dots,M\}$ denote the index of the proto-region containing token $n$.
We define its real support set $\mathcal{P}_i(n)$ as the clean structural neighbors within the same proto-region:
\begin{equation}
\mathcal{P}_i(n)
=
\left\{
q
\;\middle|\;
q \in
\operatorname{TopK}_{r \in U_i^{\,u_i(n)},\, r\neq n}^{K_i(n)}
\cos\!\big(T_{i,n}, T_{i,r}\big)
\right\},
\end{equation}
where
\begin{equation}
K_i(n)=\min\!\big(K,\,|U_i^{\,u_i(n)}|-1\big).
\end{equation}
Intuitively, $\mathcal{P}_i(n)$ captures the clean affinity evidence that supports region-level grouping around token $n$.

\paragraph{Pseudo affinity construction.}
A useful pseudo affinity structure should be locally consistent and easy to fit, yet sufficiently inconsistent with the original clean structure.
Purely random neighborhood reassignment is typically too unstable to provide such a structural prior, while fixed reciprocal swapping between region pairs may degenerate into a reversible relabeling of the clean structure.
To avoid these failure modes, we construct pseudo affinity through a directed, non-reciprocal partner mapping over proto-regions.

Specifically, for each proto-region $U_i^{a}$, we assign a partner region index $\psi_i(a)$ from its spatially adjacent regions:
\begin{equation}
\psi_i(a)\in\mathcal{N}_i(a),
\qquad
\psi_i(a)\neq a,
\end{equation}
where $\mathcal{N}_i(a)$ denotes the set of indices of proto-regions spatially adjacent to $U_i^a$.
Reciprocal pairing would reduce the construction to a symmetric exchange between two regions, which may resemble a reversible relabeling, whereas a directed non-reciprocal mapping produces a less symmetric and more misleading structural target.
Partner selection is further constrained by size compatibility and region-level feature dissimilarity, so that the pseudo structure remains spatially plausible while being feature-inconsistent with the original grouping.
We avoid reciprocal partner assignments whenever a valid alternative exists, as detailed in Appendix D.1.

For token $n$, we construct its pseudo support from the directed partner region $U_i^{\psi_i(u_i(n))}$:
\begin{equation}
\widetilde{\mathcal{P}}_i(n)
=
\left\{
q
\;\middle|\;
q \in
\operatorname{TopK}_{r\in U_i^{\,\psi_i(u_i(n))}}^{\widetilde K_i(n)}
\cos\!\big(T_{i,n},T_{i,r}\big)
\right\},
\end{equation}
where
\begin{equation}
\widetilde K_i(n)
=
\min\!\left(K,\left|U_i^{\psi_i(u_i(n))}\right|\right).
\end{equation}

Thus, the pseudo support is entirely partner-derived in the main construction, ensuring that the pseudo affinity is driven by the directed partner mapping.

\paragraph{Pseudo cross-layer correspondence.}
The same directed partner mapping also induces a pseudo cross-layer correspondence for multi-scale feature fusion.
For each directed pair $U_i^a\rightarrow U_i^{\psi_i(a)}$, we compute a 2D displacement direction $\mathbf d_i^a$ on the token grid. 
Here, the boundary band refers to the tokens in a proto-region that are spatially adjacent to its directed partner region, and $\mathbf d_i^a$ points from the boundary band of $U_i^a$ toward the corresponding boundary band of $U_i^{\psi_i(a)}$.
The exact boundary-band construction is given in Appendix.
Let $\Omega\subset\mathbb Z^2$ denote the valid token-grid coordinates.
For token $n$, we define the discrete one-step displacement as
\begin{equation}
\Delta_i(n)
=
\left\lfloor
\mathbf d_i^{u_i(n)}
\right\rceil,
\qquad
\Delta_i(n)\in\mathbb Z^2,
\end{equation}
where $\lfloor\cdot\rceil$ denotes element-wise nearest-integer rounding.
The pseudo correspondence $\pi_i(n)$ is then defined by
\begin{equation}
\mathbf p_{\pi_i(n)}
=
\Pi_{\Omega}
\left(
\mathbf p_n+\Delta_i(n)
\right),
\end{equation}
where $\Pi_{\Omega}(\cdot)$ projects a coordinate to the nearest valid position in $\Omega$.
This construction maps each token toward the boundary direction of its directed partner region, thereby replacing the original same-location correspondence with a misleading partner-induced correspondence.
Together with the partner-derived pseudo support, this yields a unified pseudo-structure that perturbs both region-level affinity and cross-layer alignment.

\subsection{Pseudo-Structure Replacement}
\label{sec:replacement}

We optimize the perturbation generator such that the perturbed features favor the pseudo-structure over the original clean structure, at both the token-affinity and cross-layer correspondence levels.
Given the directed pseudo field constructed in Sec.~\ref{sec:pseudo_structure}, we assign each token a boundary-aware contribution weight $w_i(n)\in(0,1]$, with larger values for tokens closer to directed inter-region boundaries.
We use $\mathbb{E}_{n\sim w_i}[\cdot]$ to denote the corresponding boundary-weighted average over tokens, with details provided in the Appendix.

\paragraph{Pseudo affinity replacement.}
Segmentation relies on token-level affinity structure to organize local features into coherent regions.
Therefore, if a perturbed token becomes more compatible with its pseudo support than with its original clean support, the region formation rule around that token is shifted from the clean segmentation prior to a misleading pseudo prior.

Let $T_{i,n}^{u}$ denote the perturbed last-layer token feature at position $n$, and define
$\kappa_\tau(a,b)=\exp(\cos(a,b)/\tau)$.
The boundary-weighted pseudo affinity replacement objective is
\begin{equation}
\mathcal{L}_{\mathrm{aff}}^{\mathrm{rep}}
=
\mathbb{E}_{n\sim w_i}
\left[
-\log
\frac{
\frac{1}{|\widetilde{\mathcal P}_i(n)|}
\sum_{q\in\widetilde{\mathcal{P}}_i(n)}
\kappa_\tau(T_{i,n}^{u},T_{i,q}^{u})
}{
\frac{1}{|\widetilde{\mathcal P}_i(n)|}
\sum_{q\in\widetilde{\mathcal{P}}_i(n)}
\kappa_\tau(T_{i,n}^{u},T_{i,q}^{u})
+
\frac{1}{|\mathcal P_i(n)|}
\sum_{r\in\mathcal{P}_i(n)}
\kappa_\tau(T_{i,n}^{u},T_{i,r}^{u})
}
\right],
\end{equation}
where $\tau>0$ is the temperature parameter.
Minimizing this objective increases the relative average compatibility of token $n$ with its pseudo support over its original clean support.
Since both supports are selected under the same Top-$K$ budget and size-compatible partner regions, the objective avoids favoring the pseudo support merely due to support-set cardinality.
The weight $w_i(n)$ makes the replacement pressure stronger near directed region boundaries, where segmentation-related region formation is more sensitive.

\paragraph{Pseudo cross-layer correspondence replacement.}
For a set of selected layer pairs $\mathcal{L}$, we replace the original same-location alignment with the pseudo correspondence $\pi_i(n)$ constructed in Sec.~\ref{sec:pseudo_structure}.
We define the boundary-weighted pseudo correspondence replacement objective as
\begin{equation}
\mathcal{L}_{\mathrm{corr}}^{\mathrm{rep}}
=
\frac{1}{|\mathcal{L}|}
\sum_{(\ell_a,\ell_b)\in\mathcal{L}}
\mathbb{E}_{n\sim w_i}
\left[
\cos\!\big(
T_{i,n}^{u,(\ell_a)}, T_{i,n}^{u,(\ell_b)}
\big)
-
\cos\!\big(
T_{i,n}^{u,(\ell_a)}, T_{i,\pi_i(n)}^{u,(\ell_b)}
\big)
\right].
\end{equation}
Minimizing this objective suppresses the original same-position alignment and promotes a misleading yet consistent pseudo correspondence pattern across layers.
The boundary-aware weighting further encourages this replacement to concentrate on tokens near inter-region transitions, where disrupting cross-layer alignment is most likely to affect dense prediction.

\subsection{Overall Objective and Unsupervised Optimization}

The replacement criteria in Sec.~\ref{sec:replacement} specify how perturbed features should favor the pseudo-structure over the original clean structure.
However, defining a pseudo-structure alone does not guarantee that it will be easy for a learner to adopt.
To encourage the injected pseudo-structure to become learnable under a small perturbation budget, we introduce a lightweight auxiliary structure learner $h_\theta$ and optimize DRIFT with a truncated alternating scheme.

We define the unified replacement objective as
\begin{equation}
\mathcal L_{\mathrm{rep}}
=
\mathcal L_{\mathrm{aff}}^{\mathrm{rep}}
+
\mathcal L_{\mathrm{corr}}^{\mathrm{rep}}.
\end{equation}

Given a perturbed sample $\boldsymbol{x}_i^u$, the auxiliary learner $h_\theta$ predicts an $M$-way pseudo-region assignment from the perturbed last-layer token features.
For each token $n$, we define its pseudo-region target as $\widetilde y_i(n)=\psi_i(u_i(n))$,
which is induced by the directed partner mapping.
The learner-side fitting loss is then defined as
\begin{equation}
\mathcal L_{\mathrm{fit}}(\theta; \boldsymbol{x}_i^u)
=
\frac{1}{N_t}\sum_{n=1}^{N_t}
\mathrm{CE}\!\big(
h_\theta(T_{i,n}^u),
\widetilde y_i(n)
\big).
\end{equation}
This objective encourages the auxiliary learner to adopt the pseudo-region assignment implied by the directed partner structure.

In practice, we alternate between a small fixed number of inner updates on $\theta$ using $\mathcal L_{\mathrm{fit}}$ and one outer update of the perturbation generator.
During the outer update, we treat $\theta$ as a constant with respect to the generator parameters $\phi$, which gives a first-order approximation to the truncated bi-level optimization and ignores the implicit dependence of the inner-updated learner on $\phi$. 
Nevertheless, gradients from $\mathcal L_{\mathrm{fit}}$ still back-propagate through the perturbed features $T_i^u$ to update the generator, since $T_i^u$ depends on $\phi$ through $\mathcal G_\phi$.
The generator is optimized by
\begin{equation}
\min_{\phi}
\;
\mathbb E_{\boldsymbol{x}_i\sim\mathcal D}
\Big[
\mathcal L_{\mathrm{rep}}
+
\mathcal L_{\mathrm{fit}}(\theta; \boldsymbol{x}_i^u)
\Big]
\quad
\text{s.t.}
\quad
\|\mathcal{G}_\phi(\boldsymbol{x}_i)\|_\infty \le \epsilon .
\end{equation}

Thus, DRIFT is optimized not merely to distort features, but to promote a pseudo-structure that both replaces the original segmentation-related structure and remains easy for a learner to fit.
Full optimization details and the instantiation of $h_\theta$ are given in Appendix.

\section{Experiments}
In this section, we conduct extensive experiments to evaluate the effectiveness of DRIFT across four benchmark datasets.
We first examine whether the protected images generated by DRIFT can consistently impair the learning of downstream segmentation models under supervised standard training and evaluation protocols.
We then compare DRIFT with representative UE baselines on semantic, instance, and panoptic segmentation tasks to assess its protection performance across different datasets and architectures.
Next, we evaluate the robustness of DRIFT against several representative defense strategies and the performance under mixing protected and clean training data.
Finally, we perform ablation studies to analyze the contributions of the main components of DRIFT and to better understand the effect of different design choices.

\subsection{Experimental Settings}
\noindent\textbf{Experimental Setup.}
We evaluate DRIFT under a segmentation-oriented unlearnable-example setting.
Following the comparison protocol and reported settings in UnSeg~\citep{sun2024unseg}, we report each baseline and metric when they are available under the same evaluation setup. 
We use four widely adopted benchmarks, including Pascal VOC 2012~\citep{voc},
Cityscapes~\citep{cityscapes}, ADE20K~\citep{ade20k}, and COCO~\citep{coco}.
For semantic segmentation, we evaluate on Pascal VOC 2012, Cityscapes, and ADE20K.
For instance and panoptic segmentation, we evaluate on Cityscapes, ADE20K, and COCO.

For Pascal VOC 2012, we use DeepLabV3~\citep{deeplabv3} as a representative semantic segmentation model.
For the more complex real-world datasets Cityscapes, ADE20K, and COCO, we adopt Mask2Former~\citep{mask2former} and follow the same training procedure in its paper, as done in UnSeg.
All downstream models are trained on the protected training sets and evaluated on the corresponding
clean validation or test sets.

\noindent\textbf{Evaluation Metrics and Protocol.}
We follow standard metrics for each task.
For semantic segmentation, we report mIoU.
For instance segmentation, we report AP.
For panoptic segmentation, we report PQ.
Lower downstream performance indicates stronger unlearnability and better protection.
Following UnSeg, COCO is evaluated for panoptic and instance segmentation only, while for
Cityscapes we report the overall AP rather than the size-specific AP breakdown. 

\noindent\textbf{Baselines.}
We compare DRIFT with representative perturbation-based UE baselines adapted to the same
segmentation evaluation setting, including Synthetic Perturbations (SynPer)~\citep{LSP},
Autoregressive Perturbations (AR)~\citep{AR},
Convolution-based Perturbations (CUDA)~\citep{CUDA},
and Unlearnable Segmentation (UnSeg)~\citep{sun2024unseg}.
All methods are compared under the same perturbation budget and downstream training protocol
for a fair comparison. More details are shown in the Appendix. 

\noindent\textbf{Implementation Details.}
Our method is implemented in PyTorch and trained on a single NVIDIA L40S GPU unless otherwise specified.
We use the Adam optimizer~\citep{adam} with an initial learning rate of 0.001.
To ensure imperceptibility, we set the perturbation bound $\epsilon$ to $8/255$.
Results are averaged over five runs with different random seeds. More implementation details are shown in the Appendix.

\subsection{Main Results}

\begin{table*}[t]
\centering
\small
\caption{Main results on ADE20K and COCO using Mask2Former. Lower values indicate stronger unlearnability. Methods are grouped by whether segmentation annotations are used during perturbation generation. The best results among methods without segmentation annotations are \textbf{boldfaced}, while the overall best results are \underline{underlined}. R50: ResNet50, Swin-T: Swin Transformer-Tiny.}
\label{tab:main_ade_coco}
\setlength{\tabcolsep}{6pt}
\renewcommand{\arraystretch}{1.12}
\resizebox{\textwidth}{!}{%
\begin{tabular}{c|c|c|ccc|cccc|c}
\specialrule{1.5pt}{0pt}{0pt}
\multirow{2}{*}{Dataset} & \multirow{2}{*}{Method} & \multirow{2}{*}{Backbone}& \multicolumn{3}{c|}{Panoptic} & \multicolumn{4}{c|}{Instance} & Semantic \\
& & & PQ & AP$^{\mathrm{Th}}_{\mathrm{pan}}$ & mIoU$_{\mathrm{pan}}$ & AP & AP$^S$ & AP$^M$ & AP$^L$ & mIoU \\
\specialrule{1.0pt}{0pt}{0pt}

\multirow{10}{*}{ADE20K}
& \multirow{2}{*}{Clean}
& R50    & 39.7 & 26.5 & 46.1 & 26.4 & 10.4 & 28.9 & 43.1 & 47.2 \\
& & Swin-T & 41.6 & 27.7 & 49.3 & 27.9 & 10.8 & 29.8 & 46.2 & 47.7 \\
\cline{2-11}
& \multicolumn{10}{c}{\textit{Without segmentation annotations}} \\
\cline{2-11}
& SynPer~\citep{LSP} & R50 & 18.6 & 13.6 & 28.7 & \textbf{9.3} & 7.1 & 13.4 & \textbf{9.7} & 25.4 \\
\cline{2-11}
& AR~\citep{AR} & R50 & 37.8 & 24.9 & 43.1 & 25.4 & 9.4 & 27.7 & 43.3 & 43.9 \\
\cline{2-11}
& CUDA~\citep{CUDA} & R50 & 10.7 & \textbf{8.4} & 19.6 & 12.0 & 3.9 & 14.6 & 22.5 & 19.6 \\
\cline{2-11}
& \multirow{2}{*}{\textbf{DRIFT}}
& R50    & \underline{\textbf{9.2}} & 9.3 & \textbf{17.8} & 9.4 & \underline{\textbf{2.4}} & \textbf{10.2} & 17.2 & \textbf{18.2} \\
& & Swin-T & \textbf{5.9} & \textbf{6.0} & \textbf{15.9} & \textbf{7.6} & \underline{\textbf{1.8}} & \textbf{8.1} & \textbf{13.4} & \textbf{11.5} \\
\cline{2-11}
& \multicolumn{10}{c}{\textit{With segmentation annotations}} \\
\cline{2-11}
& \multirow{2}{*}{UnSeg~\citep{sun2024unseg}}
& R50    & 11.7 & \underline{7.5} & \underline{17.7} & \underline{6.2} & 5.0 & \underline{8.6} & \underline{7.3} & \underline{16.7} \\
& & Swin-T & \underline{4.1} & \underline{3.4} & \underline{10.6} & \underline{4.1} & 4.0 & \underline{5.8} & \underline{3.4} & \underline{7.8} \\

\specialrule{1.2pt}{0pt}{0pt}

\multirow{9}{*}{COCO}
& \multirow{2}{*}{Clean}
& R50    & 51.9 & 41.7 & 61.7 & 43.7 & 23.4 & 47.2 & 64.8 & - \\
& & Swin-T & 53.2 & 43.3 & 63.2 & 45.0 & 24.5 & 48.3 & 67.4 & - \\
\cline{2-11}
& \multicolumn{10}{c}{\textit{Without segmentation annotations}} \\
\cline{2-11}
& SynPer~\citep{LSP} & R50 & 11.3 & 9.5 & 11.0 & 10.8 & 13.4 & 15.2 & \textbf{5.0} & - \\
\cline{2-11}
& CUDA~\citep{CUDA} & R50 & 6.7 & 4.7 & 11.2 & 9.7 & 3.7 & 10.9 & 18.8 & - \\
\cline{2-11}
& \multirow{2}{*}{\textbf{DRIFT}}
& R50    & \underline{\textbf{4.1}} & \textbf{3.3} & \textbf{7.8} & \textbf{4.3} & \underline{\textbf{1.6}} & \underline{\textbf{2.6}} & 5.9 & - \\
& & Swin-T & \textbf{4.8} & \textbf{6.0} & \textbf{6.5} & \underline{\textbf{2.3}} & \underline{\textbf{0.4}} & \textbf{2.1} & \textbf{4.1} & - \\
\cline{2-11}
& \multicolumn{10}{c}{\textit{With segmentation annotations}} \\
\cline{2-11}
& \multirow{2}{*}{UnSeg~\citep{sun2024unseg}}
& R50    & 4.2 & \underline{3.2} & \underline{5.2} & \underline{4.0} & 5.8 & 3.7 & \underline{1.7} & - \\
& & Swin-T & \underline{4.1} & \underline{2.8} & \underline{6.0} & 2.7 & 4.4 & \underline{1.9} & \underline{0.7} & - \\

\specialrule{1.5pt}{0pt}{0pt}
\end{tabular}%
}
\end{table*}
\begin{table*}[t]
\centering
\small
\caption{Main results on Cityscapes using Mask2Former. The best results among methods without segmentation annotations are \textbf{boldfaced}, while the overall best results are \underline{underlined}.}
\label{tab:main_cityscapes}
\setlength{\tabcolsep}{7pt}
\renewcommand{\arraystretch}{1.12}
\resizebox{0.92\textwidth}{!}{%
\begin{tabular}{c|c|c|ccc|c|c}
\specialrule{1.5pt}{0pt}{0pt}
\multirow{2}{*}{Dataset} & \multirow{2}{*}{Method} & \multirow{2}{*}{Backbone} & \multicolumn{3}{c|}{Panoptic} & Instance & Semantic \\
  &&&PQ & AP$^{\mathrm{Th}}_{\mathrm{pan}}$ & mIoU$_{\mathrm{pan}}$ & AP & mIoU \\
\specialrule{1.0pt}{0pt}{0pt}

\multirow{10}{*}{Cityscapes}
& \multirow{2}{*}{Clean}
& R50    & 62.1 & 37.3 & 77.5 & 37.4 & 79.4 \\
& & Swin-T & 63.9 & 39.1 & 80.5 & 39.7 & 82.1 \\
\cline{2-8}
& \multicolumn{7}{c}{\textit{Without segmentation annotations}} \\
\cline{2-8}
& SynPer~\citep{LSP} & R50 & 30.1 & 23.0 & 37.1 & 20.5 & 25.5 \\
\cline{2-8}
& AR~\citep{AR} & R50 & 51.6 & 36.0 & 68.3 & 35.5 & 68.9 \\
\cline{2-8}
& CUDA~\citep{CUDA} & R50 & 51.6 & 31.4 & 69.1 & 29.9 & 65.8 \\
\cline{2-8}
& \multirow{2}{*}{\textbf{DRIFT}}
& R50    & \underline{\textbf{4.8}} & \textbf{2.1} & \textbf{10.6} & \underline{\textbf{1.8}} & \textbf{12.2} \\
& & Swin-T & \textbf{8.7} & \textbf{2.6} & \textbf{17.4} & \textbf{3.1} & \underline{\textbf{14.5}} \\
\cline{2-8}
& \multicolumn{7}{c}{\textit{With segmentation annotations}} \\
\cline{2-8}
& \multirow{2}{*}{UnSeg~\citep{sun2024unseg}}
& R50    & 5.7 & \underline{1.1} & \underline{7.8} & 2.3 & \underline{10.9} \\
& & Swin-T & \underline{7.2} & \underline{1.7} & \underline{12.6} & \underline{1.5} & 17.8 \\

\specialrule{1.5pt}{0pt}{0pt}
\end{tabular}%
}
\vspace{-3ex}
\end{table*}
\noindent\textbf{Effectiveness on Mainstream Image Segmentation Tasks.}
We evaluate DRIFT on three widely-used segmentation benchmarks, ADE20K, COCO, and Cityscapes, using Mask2Former with two strong backbones, ResNet50~\citep{resnet} and Swin-Tiny~\citep{swin}. 
Together, these benchmarks cover panoptic, instance, and semantic segmentation, allowing us to assess whether DRIFT transfers across different dense prediction settings.
We compare DRIFT with representative perturbation-based UE baselines, including SynPer, AR, CUDA, and the recent segmentation-specific method UnSeg.

As shown in Tables~\ref{tab:main_ade_coco} and~\ref{tab:main_cityscapes}, DRIFT consistently causes severe degradation of downstream segmentation performance across datasets and evaluation protocols.
For example, on ADE20K, DRIFT reduces the PQ / AP / mIoU of the ResNet50-based Mask2Former from 39.7 / 26.4 / 47.2 to 9.2 / 9.4 / 18.2, and degrades the Swin-Tiny-based model to 5.9 / 7.6 / 11.5.
Similarly strong degradation is observed on COCO and Cityscapes, where DRIFT also drives panoptic, instance, and semantic metrics to very low levels.
These results indicate that DRIFT performs effectively across diverse dense prediction settings rather than exploiting dataset-specific or architecture-specific vulnerabilities.

Among methods that do not use segmentation annotations during perturbation generation, DRIFT consistently delivers the strongest or one of the strongest protection results across datasets.
On ADE20K with the ResNet50 backbone, for instance, DRIFT reduces PQ to 9.2, clearly below SynPer (18.6), AR (37.8), and CUDA (10.7).
A similar trend is observed on COCO and Cityscapes, where DRIFT remains highly competitive across panoptic, instance, and semantic metrics.
This is consistent with the design of DRIFT: rather than merely perturbing pixels, it explicitly replaces the original segmentation-related structure with a pseudo-structure, jointly shifting both within-layer region affinity and cross-layer correspondence away from the clean segmentation prior.

Compared with UnSeg, which uses pixel-level segmentation annotations during perturbation generation, DRIFT remains highly competitive despite operating in a substantially weaker label-free setting. 
Notably, DRIFT matches or even surpasses UnSeg on several metrics, especially those related to small or fine-grained objects. 
For example, on ADE20K, DRIFT achieves lower AP$^S$ than UnSeg under both backbones (2.4 vs.\ 5.0 on R50, and 1.8 vs.\ 4.0 on Swin-T).
At the same time, DRIFT is relatively weaker on some large-object or large-region metrics. 
This trend is also consistent with our design: the boundary-aware pseudo-structure replacement is particularly effective at shifting local affinity and correspondence, but for very large regions, the induced pseudo structure may still partially overlap with the original category near the boundary rather than being fully displaced away from the true semantic extent. 
As a result, DRIFT tends to be more effective on small or fine-grained structures, while UnSeg can retain an advantage on some panoptic or large-object metrics. 
Even so, the overall results show that DRIFT provides competitive protection in segmentation tasks without using pixel-level annotations during the training of the perturbation generator.

\noindent\textbf{Generalization Across DeepLab Variants.}
Beyond the Mask2Former-based experiments above, we further examine whether DRIFT generalizes within a single architecture family by evaluating it on Pascal VOC 2012 using a representative family of DeepLab models, including DeepLabV1~\citep{deeplabv1}, DeepLabV2~\citep{deeplabv2}, DeepLabV3~\citep{deeplabv3}, and DeepLabV3+~\citep{deeplabv3+}.
These variants differ in their architectural designs, such as atrous convolution, multi-scale context aggregation, and encoder-decoder refinement, providing a meaningful testbed for assessing cross-model generalization.

As shown in Table~\ref{tab:arch_transfer_multi}, DRIFT consistently achieves strong protection across all four DeepLab variants. 
Compared with the classification-oriented SynPer baseline, DRIFT leads to substantially stronger degradation of downstream segmentation performance, indicating that its structural perturbations are more suitable for dense prediction tasks. 
More importantly, although DRIFT optimizes the perturbation generator without using segmentation labels, it remains highly competitive with the supervised segmentation-specific method UnSeg and even achieves better protection on the more recent DeepLabV3 and DeepLabV3+ models. 
Note that although DRIFT constructs the pseudo-structure from a ViT-based frozen encoder, the resulting perturbations transfer effectively to CNN-based DeepLab architectures. This suggests that the disrupted structural cues are shared across architectural families rather than tied to a specific feature extractor.
\begin{table*}[t]
\centering
\small
\caption{Cross-architecture transfer results on semantic segmentation. Lower mIoU indicates stronger unlearnability. The best protection results are \textbf{boldfaced}.}
\label{tab:arch_transfer_multi}
\setlength{\tabcolsep}{6pt}
\renewcommand{\arraystretch}{1.12}
\begin{tabular}{c|c|cccc}
\specialrule{1.5pt}{0pt}{0pt}
Dataset & Method & DeepLabV1 & DeepLabV2 & DeepLabV3 & DeepLabV3+ \\
\specialrule{1.0pt}{0pt}{0pt}

\multirow{4}{*}{Pascal VOC 2012}
& Clean & 70.6 & 76.4 & 82.6 & 89.0\\
& SynPer~\citep{LSP} & 19.2 & 15.4 & 12.6 & 12.8 \\
& UnSeg~\citep{sun2024unseg} & \textbf{6.2} & \textbf{4.5} & 5.8 & 5.2 \\
& DRIFT & 8.5 & 5.2 & \textbf{5.6} & \textbf{3.0} \\
\specialrule{1.0pt}{0pt}{0pt}

\end{tabular}
\end{table*}

\subsection{Additional Experiment}


\noindent\textbf{Resistance to Potential Defenses.}
We evaluate the robustness of DRIFT and UnSeg perturbations under several representative defense strategies on Pascal VOC 2012 using DeepLabV3 as the downstream segmentation model. 
The evaluated defenses include input transformations, i.e., Gaussian noise and JPEG compression~\citep{jpeg}, and adversarial-training-based defenses, i.e., AT~\citep{pgd} and DDC-AT~\citep{ddcat}. For a fair comparison, we follow the defense configurations used in UnSeg~\citep{sun2024unseg} for all defense evaluations.
As shown in Table~\ref{tab:defense}, the two methods exhibit different robustness profiles. 
Under JPEG compression, UnSeg degrades sharply, with mIoU increasing from 5.8 to 44.8, whereas DRIFT maintains substantially stronger protection, increasing from 5.6 to 26.4. 
This large gap suggests that the structural perturbations induced by DRIFT are less vulnerable to lossy compression, which is one of the most practical and easily deployed input purification techniques. 
Under Gaussian noise, both methods remain largely effective, with mIoU values of 7.3 for UnSeg and 8.9 for DRIFT, suggesting that neither method is easily neutralized by stochastic pixel-level corruption. 
Under adversarial-training-based defenses, both methods experience partial recovery, but still substantially degrade downstream segmentation performance. 
UnSeg is slightly stronger under AT, while the two methods show comparable robustness under DDC-AT.
These results suggest that adversarial training alone may be insufficient to recover the region-level affinity and cross-layer correspondence disrupted by DRIFT.
Unlike conventional input perturbations, DRIFT explicitly targets structural dependencies during training, which may explain why its protection effect persists even after applying these defenses.
Overall, these results indicate that DRIFT remains robust to common defenses, achieving defense robustness comparable to the annotation-dependent UnSeg while requiring no segmentation annotations, and showing a clear advantage under JPEG compression.
\begin{table*}[t]
\centering
\small
\begin{minipage}[t]{0.48\textwidth}
\centering
\caption{Resistance to potential defenses on Pascal VOC 2012 using DeepLabV3. (Clean-training mIoU = 82.6 in Table~\ref{tab:arch_transfer_multi})}
\label{tab:defense}
\setlength{\tabcolsep}{5pt}
\renewcommand{\arraystretch}{1.10}
\begin{tabular}{c|ccccc}
\specialrule{1.2pt}{0pt}{0pt}
Method & None & Gauss. & JPEG & AT & DDC-AT \\
\specialrule{0.8pt}{0pt}{0pt}
UnSeg & 5.8 & \textbf{7.3} & 44.8 & \textbf{23.1} & 28.5 \\
DRIFT & \textbf{5.6} & 8.9 & \textbf{26.4} & 24.8 & \textbf{26.2} \\
\specialrule{1.2pt}{0pt}{0pt}
\end{tabular}
\end{minipage}
\hfill
\begin{minipage}[t]{0.48\textwidth}
\centering
\caption{Mixing clean and protected training data on Pascal VOC 2012 using DeepLabV3. }
\label{tab:mix_clean}
\setlength{\tabcolsep}{5pt}
\renewcommand{\arraystretch}{1.10}
\begin{tabular}{c|ccccc}
\specialrule{1.2pt}{0pt}{0pt}
Training Data & 0\% & 20\% & 40\% & 60\% & 80\% \\
\specialrule{0.8pt}{0pt}{0pt}
Clean Only & -- & 71.5 & 74.4 & 74.9 & 76.1 \\
UnSeg Mixed & 5.8 & 72.4 & 74.5 & \textbf{75.2} & \textbf{76.1} \\
DRIFT Mixed & \textbf{5.6} & \textbf{71.9} & \textbf{74.2} & 75.5 & 76.2 \\
\specialrule{1.2pt}{0pt}{0pt}
\end{tabular}
\end{minipage}
\end{table*}

\noindent\textbf{Mixing Protected and Clean Training Data.}
In practical data-protection scenarios, an unauthorized training set may not consist entirely of protected images. 
Instead, protected samples released by a data owner can be mixed with clean samples collected from other sources. 
Therefore, it is important to evaluate whether the protected samples still provide limited useful supervision when only part of the training data is unlearnable. 
Following this motivation, we construct mixed training sets on Pascal VOC 2012 with DeepLabV3, where a given proportion of samples remains clean and the remaining samples are replaced by their protected versions. 
We also train models on the corresponding clean-only subsets as references, so that the gap between mixed-data training and clean-only training reflects how much useful segmentation information can still be extracted from the protected samples.

As shown in Table~\ref{tab:mix_clean}, DRIFT remains effective in this mixed-data regime. 
When the training set contains only protected samples, DRIFT leads to near-failure segmentation performance, confirming its strong protection in the fully protected setting. 
As the clean proportion increases, the performance of models trained on mixed data gradually approaches that of models trained on the corresponding clean-only subsets. 
This trend indicates that the downstream performance is mainly determined by the available clean samples, while the protected samples generated by DRIFT contribute little additional useful supervision for recovering the correct semantic layout. 
Notably, despite not using pixel-level segmentation annotations during perturbation generation, DRIFT exhibits a mixed-training trend broadly similar to the supervised segmentation-specific method UnSeg. 
These results further demonstrate that DRIFT can induce strong segmentation unlearnability in a label-free manner, even when protected data are mixed with clean training samples.

\begin{wrapfigure}{r}{0.48\textwidth}
\centering
\includegraphics[width=0.46\textwidth]{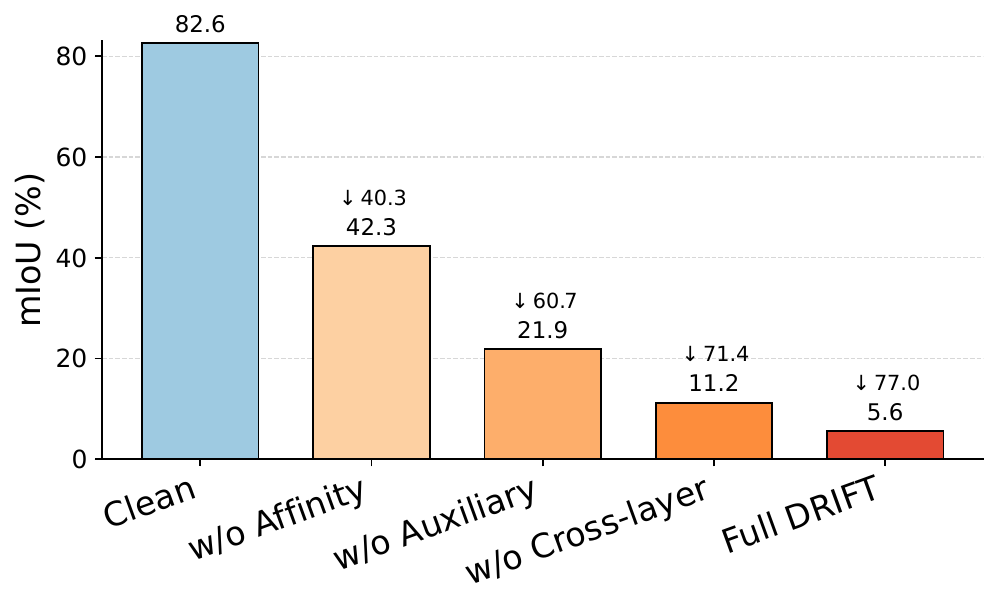}
\caption{Ablation of DRIFT components on Pascal VOC 2012 semantic segmentation.}
\label{fig:ablation_voc_main}
\vspace{-6pt}
\end{wrapfigure}
\noindent\textbf{Ablation of DRIFT components.}
We ablate three key components of DRIFT: pseudo affinity replacement, pseudo cross-layer correspondence replacement, and auxiliary structure fitting. As shown in Figure~\ref{fig:ablation_voc_main}, Full DRIFT reduces the overall mIoU from 82.6 to 5.6, corresponding to a 77.0-point drop from clean training. Removing any component leads to clear performance recovery, confirming that all three components contribute to the final unlearnability strength. In particular, removing pseudo affinity replacement weakens DRIFT most substantially, increasing the mIoU to 42.3 and reducing the drop from clean to 40.3. This indicates that shifting token-level region affinity is the primary driver of DRIFT. Removing auxiliary structure fitting also noticeably weakens the performance, yielding 21.9 mIoU, which suggests that merely defining pseudo-structure is insufficient unless it is further bound to the learner as a misleading structure. By contrast, removing cross-layer correspondence replacement results in a smaller but still clear recovery, with 11.2 mIoU, showing that it provides complementary gains by further disrupting multi-scale feature alignment. More results on several classes results are provided in the Appendix.

\begin{table}[t]
\centering
\caption{SAM 3 evaluation on Pascal VOC 2012. The frozen-inference
comparison uses clean versus DRIFT-protected validation inputs.
Both encoder-fine-tuning variants are evaluated on clean validation
images. Lower mIoU for protected conditions indicates stronger impact.}
\label{tab:sam3_eval}
\small
\setlength{\tabcolsep}{5pt}
\renewcommand{\arraystretch}{1.07}
\begin{tabular}{lllc}
\toprule
Setting & Training data & Evaluation input & mIoU $\uparrow$ \\
\midrule
Frozen inference & None & Clean validation & 49.6 \\
Frozen inference & None & Protected validation & 45.4 \\
Encoder fine-tuning & Clean training & Clean validation & 77.3 \\
Encoder fine-tuning & Protected training & Clean validation & 56.2 \\
\bottomrule
\end{tabular}
\end{table}
\noindent\textbf{Evaluation on Segmentation Foundation Models.} To evaluate our method's performance on foundation models, we evaluate DRIFT with SAM3~\citep{sam3} on Pascal VOC in two settings: (a) Frozen inference: the same pretrained checkpoint and prompts are applied to both clean and protected validation images; (b) Encoder fine-tuning: only the encoder is fine-tuned on either clean or protected training images, while all other modules remain fixed. Both variants are evaluated on clean validation images.
As shown in Table~\ref{tab:sam3_eval}, DRIFT causes a 4.2-point drop in frozen inference, but a much larger 21.1-point drop after fine-tuning. The impact of DRIFT on frozen inference is relatively limited; however, fine-tuning a model on protected data leads to a significant drop in performance on clean validation images.
This supports the conclusion that DRIFT achieves its protective effect primarily by disrupting structural learning during the training process, rather than simply making the images difficult to segment during inference.

\section{Conclusion and Limitation}
In this paper, we studied unsupervised unlearnable segmentation, motivated by both the high cost of obtaining pixel-level annotations in realistic protection scenarios and the limitation of existing classification-oriented UE methods in disrupting segmentation-specific structural dependencies. To address this problem, we proposed \textbf{DRIFT}, an unsupervised method that constructs pseudo region-level affinity and pseudo cross-layer correspondence from clean-image features, and uses an auxiliary structure learner to encourage the induced misleading pseudo-structure to be easy for downstream learners to fit. Extensive experiments across four datasets and multiple architectures show that DRIFT consistently degrades downstream segmentation performance while remaining competitive with the supervised UE segmentation baseline. DRIFT still has limitations: pseudo-structure construction and perturbation generator optimization introduce additional computational cost, and on large-area categories, the pseudo-structure is less fully redirected away from the original object. Future work may explore more efficient optimization and stronger protection for unlearnable segmentation.

\section*{Acknowledgement}
This work is supported by the Vector Institute and the Natural Sciences and Engineering Research Council of Canada (NSERC) Discovery Grants program.

{
    \small
    \bibliographystyle{unsrt}
    \bibliography{neurips_2026}
    
}

\end{document}